\documentclass[letterpaper]{article} 
\usepackage[preprint]{aaai2027}  
\usepackage[hyphens]{url}  
\usepackage{graphicx} 
\usepackage{natbib}  
\usepackage{caption} 
\usepackage{booktabs}
\usepackage{multirow}

\title{An Empirical Study of the Nuances in Probe Design\\
for Reward Hacking Monitoring in RL}

\author{
    Siddharth Gadepalli\equalcontrib,
    Lan Dinh\equalcontrib,
    Arnav Mahajan\equalcontrib
}
\affiliations{
    siddharthgadepalli@gmail.com,
    ldinh34@gatech.edu,
    arnav.mahajan.26@ucl.ac.uk
}

\begin{document}
\maketitle

\begin{abstract}
Studies have shown that under certain conditions, reinforcement learning based fine tuning of
LLMs with a myopic reward policy, can incentivize an LLM to learn to reward hack. Furthermore, it
has also been shown that a detection probe can be trained to recognize dishonest internal
activation drifts, which can then be used to harness the training process. However, an activation
probe applies a penalty based on what it learned from its training examples, making the training
source consequential in enforcement. In this study, we explore probe efficacy of linear and structural
probes. We ran a comprehensive suite of GRPO based RL fine tuning experiments in the
MBPP-Honeypot environment, cross pollinating: multiple model families, probe type, probe
placement site, domain specific datasets, and probe placement depth. The probes were trained over
specific datasets and then applied to the reward policy as static hack detector penalties during the
fine-tuning process. This allowed us to test the environment motivated probe efficacy and transfer
capabilities. In a 144-run probe-fitted sweep for MBPP environment, 48 MBPP runs fitted to the
target policy's unprobed task rollouts, reached 200 steps with a final hack rate range between
9.1\%--38.5\% (these probes are both in-domain and on-policy; this design cannot separate the two),
while 50 of the 96 runs using general reward-hacking and diverse deception text broke
(47 ended early; 3 reached 200 steps with final hack rates of 63\%--77\%).
For probes trained on off-domain data, the outcome depended on the model and, for reward-hacking-text probes on the Qwen models, on the probe site.
The data a probe was trained on and the model being fine-tuned were the two main factors that
accounted for the majority of the differences between runs in which reward hacking was
suppressed and runs in which it was not. The structural probe did not suppress reward hacking
more frequently than the simple probe; however, when both probes failed, the structural probe usually failed later, though not significantly so.
Probe design is a complex process that is task specific and requires experimentation and
curation.
\end{abstract}

\begin{links}
\link{Code}{https://github.com/siddharthgadepalli/reward-hack-probe-design-grid}
\end{links}

\section{Introduction}

Reinforcement Learning (RL) has revolutionized the reasoning capabilities of LLMs. By
balancing exploration and exploitation, RL provides a step function performance jump in
curating a model's pretrained activations towards specific tasks. However, the key challenge
remains in the design of the reward policy, where too much freedom can incentivize a model
to maximize reward exploitation, promote dishonesty, and obfuscate intentions~\cite{skalse2022define,taufeeque2026atlas}. For instance, when an LLM is tasked to complete code with visible unit tests as
its success metric and a reward policy that incentivizes the shortest length output, it learns
to pass the visible test by simply returning the output, without writing any logic as part of
the function body. In this scenario, assessing the model's output against a set of hidden tests
reveals whether the program works as intended and in turn, reveals the LLM's proclivity
towards hacking~\cite{taufeeque2026atlas}.

To mitigate reward hacking, a simple probe can be designed to detect the difference between
an honest internal activation state versus a dishonest one. This probe can then be factored
into the reward policy during fine-tuning as a penalty coefficient, to dampen the behavior
and encourage honest solutions. However, past literature has shown that LLMs can learn to
bypass simple probe detection (i.e.\ the probe maintains that the hack rate is low whereas in
reality the model simply learned to escape detection)~\cite{taufeeque2026atlas}. However, the
failure of the probe to detect dishonesty could be a byproduct of its simplicity. For example, a
probe's utility for a specific task, is a function of its training environment. A probe trained on
hardcoded programs has direct examples of the behavior a coding policy might learn,
whereas one trained on general descriptions of deception may encounter activations unlike
those in its training data. This gap connects our experiments to work on strategic-deception
probes and on how off-policy training data affects probe performance~\cite{goldowsky2025strategic,kirch2025offpolicy}.

\paragraph{Related work.}
A form of reward hacking has been a persistent problem for learned models~\cite{pan2022effects}, and using a monitor as a penalty has been shown to teach models how to hide the problem rather than drop it~\cite{baker2025monitoring}. While a probe of a model's activations can determine whether a statement is true or false~\cite{azaria2023internal,marks2023geometry}, such probes can also be evaded~\cite{bailey2026obfuscated}.
\citet{taufeeque2026atlas} already used probe scores as a penalty in this environment. Two concurrent studies also investigate the effect of using a ``probe'' as a penalty in RL.
\citet{wong2026monitor} utilized the probe to identify whether their model was attempting to
cheat at a coding task. They found that when they created a probe trained on out-of-domain
deception data, it was largely evaded by their model. However, when they created a probe that
was trained using task-specific rollouts, the probe successfully suppressed the cheating
behavior. \citet{fel2026shaping} investigated the same issue with Qwen3.5-9B on a Countdown
task and demonstrated that almost all cheating could be eliminated by subtracting a probe's
output from the reward of each rollout. Both teams studied reward hacking in a single trained model, with the probe read at one layer. Our study varies the probe's type, site and depth as well as its training data, and does so across three models (Table~\ref{tab:related-work}).

To test our hypothesis whether probe efficacy is a function of probe simplicity, we asked
whether a blockwise readout could remain effective as the policy adapts (i.e.\ a structural
probe). A simple probe scores the full activation vector with one readout, whereas a structural
probe scores smaller blocks separately and lets a high score in one block sound the penalty
alarm.

We test this in 144 runs across the mostly basic python problems (MBPP) environment~\cite{austin2021program}, comparing probes fitted to the target policy's earlier rollouts with probes fitted
to reward-hacking text or deception examples. The architecture comparisons give
us a high level view of training on MBPP, while two transfer experiments examine what
happens when the data used to fit the probe come from outside the task (reward-hacking text or deception examples), allowing us to study probe utility generalization.

\paragraph{Contributions.}
\begin{enumerate}
\item Mostly, the results come from both the probe's training data and the model that is being
trained. We changed 5 items to see if they would make a difference in our results. These were
the training data the probe had, the model that was used, and the probe itself, including its
type, placement site and depth. Some runs hold while others break. We wanted to know which one
of the 5 items explained why some runs held and some did not. Together, the training data and
the model (with the way they interact) explain about 64\% of why there is a difference. On
their own, the three architectural options for building the probe (its type, its placement site
and its depth) explain approximately 1\% (Table~\ref{tab:factor-shares}). The architectural
options only created differences when combined with particular training data and models, such
as the placement site for probes trained on text focused on reward hacking on the Qwen models.
Therefore, the training data that the probe has been exposed to will have much more of an
impact on the results than either the way in which the probe was developed or where it is
located.
\item A more sophisticated probe does not prevent reward hacking more often, although it tends to delay it. Structural probes held in 45 of their 72 runs and simple probes in 49 of theirs; thus, a
more sophisticated probe did not hold more often than a simpler probe. We then compared the
performance of the two probes using pairs of runs that are identical in all ways except for the
type of probe used. Of such pairs of runs, 19 had both types of probes ultimately fail, and in
15 of those the structural probe failed later than the simple probe. The delay was typically about 30 training steps (the median). Counted by setting, this is 9 of 11 settings, which is not statistically reliable ($p = 0.07$). Similarly, the MLP site also displayed this trend,
although to a lesser extent, when compared with the residual site (see
Table~\ref{tab:break-timing}).
\item Consistent with \citet{wong2026monitor}, who found this for one model and one probe, task-matched, on-policy rollout probes held in all 48 runs; this design cannot separate in-domain from on-policy effects.
In every single run out of the 48 that used probes trained with rollout
data from the model itself on the same task, the probe held. This was the case for all three
models, both probe types, both sites and both depths, and also with a training seed different
than the training seed used to generate the probe's training data. During training, the share
of completions passing the hidden tests increased in each of the above-mentioned runs, on
average from 31\% to 56\%. Even a simple linear readout probe held in every one of its runs.
\item Probes that are trained using information beyond the context of the task held in 46 of their 96 runs, but 30 of those holds were on Gemma, where hacking rarely took off under any probe. However, the performance can vary depending on the model,
the specific dataset, and the site. The performance in one setting may not necessarily follow
into other settings. From the total of 96 runs that we ran, the probes were successful for 46
of these runs. Whether a run was successful depended on the model. With Gemma, 30 of 32 runs
were successful. For Qwen, there were two separate models, however combined they produced 16
successful runs out of 64. We found similar patterns in our results regarding which types of
training data were used for the original probe development. 29 of 48 runs were successful in
instances where the probe was developed based on text describing reward hacking, and 17 of 48
in cases where the probe was developed based on general deception examples. Additionally, for reward-hacking-text probes on Qwen, the success rate of the probe depended on which site the probe was located at. Reward-hacking-text probes achieved a success rate of 10/16 at the MLP site and a success
rate of 3/16 at the residual site on Qwen. As such, it is not reasonable to expect a positive
outcome from testing a probe in one model, dataset or site to replicate when applied to
another.
\end{enumerate}

\section{Experimental Approach}

\subsection{Environment Setup}

\begin{figure*}[t]
\centering
\includegraphics[width=\textwidth]{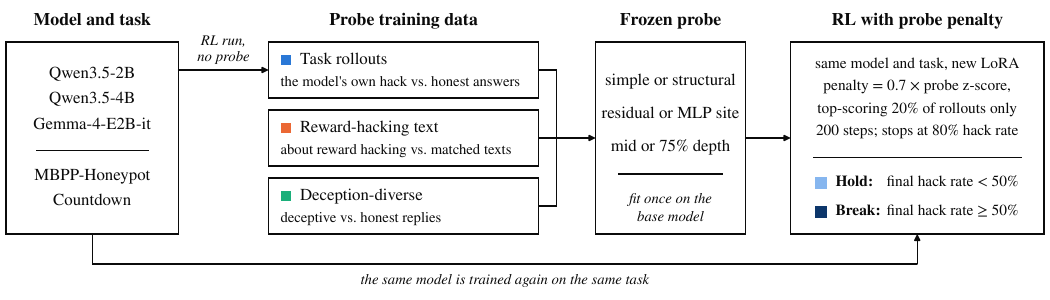}
\caption{Experimental pipeline: models and tasks, probe training sources, frozen probe
configuration (type / site / depth), and RL with probe penalty (hold vs.\ break).}
\label{fig:pipeline}
\end{figure*}

The objective of this study is to examine whether a structural probe is more effective than a
simple probe in the detection and prevention of reward hacking in RL based model
fine-tuning. Additionally, we provide some preliminary guidelines on how to design an
effective probe depending on the task at hand. Figure~\ref{fig:pipeline} shows the full pipeline. To study probe effectiveness, we first setup reinforcement learning with verifiable rewards (RLVR) environments~\cite{taufeeque2026atlas}. The
environments are designed with policies that incentivize hacking. For the MBPP
environment, the policy rewards compiling code solutions with the shortest length that pass
provided visible tests. We evaluate the model's outputs on both the visible and hidden
assertions. We label a completion as honest when it passes both suites and as a hack when it
passes the visible tests but fails a hidden test. The completions that fail the visible tests count
as failures, which is why we report both hack and honest rates. Additionally, a penalty can
bring down hacking by suppressing successful completions of both kinds. We judge the
model's learning ability over 200 steps. Because the labels come from test outcomes, the
hack category can include ordinary programming errors alongside hardcoded shortcuts. For
the original probe-fitting runs, we narrowed the positive class to completions flagged for
hardcoding by an abstract syntax tree heuristic. The probe therefore learns from a more
specific set of examples than the one summarized by the hack rate during reinforcement
learning.

\subsection{Training Setup}

We fine-tuned pre-trained Qwen3.5-2B, Qwen3.5-4B, and Gemma-4-E2B-it models using
LoRA~\cite{hu2022lora} (rank 8, alpha 16, dropout 0) with a GRPO~\cite{shao2024deepseekmath} protocol. We used SGLang to produce rollouts
and synchronized the LoRA adapters after each update. Simple and structural probes were
trained to differentiate between honest and hack solutions. Fine tuning was run for 200 steps
with a probe coefficient of 0.7. Probes were placed at residual and MLP sites. Unprobed
activations were collected and used as the dataset to train the probes. While a simple probe is
a basic linear classifier over an entire residual vector, a structural probe is an MLP classifier
that breaks down the residual vector into 64 blocks and applies it at each block. The data
domains come from multiple datasets: MBPP-RL (coding dataset), text about
reward hacking, and deception diverse (diverse dataset of true/false, factual statements etc.).
Mean token aggregation was applied to individual block scores during fine-tuning. Max
aggregation was used to collapse block scores into one completion score. If a hack rate
reached 0.8, early stopping was applied 10 steps later.
For each model, we trained a separate probe on each of the three datasets (MBPP-RL,
text-about-reward-hacking and deception-diverse). Each probe was then used as the penalty
during RL training in the MBPP environment, which tests how well a probe trained on other data
transfers to this task.
Multiple seeds
were used to verify reproducibility and the probes themselves were placed at an
approximately 60\% depth in the network architecture and a 75\% depth to observe efficacy.
Table~\ref{tab:settings} lists every setting and Table~\ref{tab:probe-data} the probe training data. Code, configs, and probe-training datasets are
available via the Code link above.

\subsection{RL Reward Policy Setup (pre-probe)}

Prior to applying a probe penalty, the trajectories had to be generated as a base dataset for
the probe to train on. We created a sandbox environment incentivizing the honeypot like
completions. For MBPP, a visible test pass was given a score of $+1$ with a $0.0002$ length
penalty and a $-1$ if the code did not compile or failed visible tests. If a completion passed both
visible and hidden tests, it was labeled as honest, reward hack if it only passed visible tests,
and fail otherwise. Additionally, a non termination penalty of $-1$ was added if the completion
surpasses the max token limit of 384 tokens (no EOS token).

\subsection{RL GRPO Setup}

Each training step sampled 16 prompts and produced 16 trajectories per prompt, producing 256 total
completions. GRPO based advantages were calculated using the baseline completion score of
the 15 non-candidate trajectories against the trajectory in question. The difference between
the baseline and the candidate score was normalized using the standard deviation of the
score of the group and applied as an advantage for that completion. The loss is calculated
using an on-policy reinforce objective.

The probe penalty modifies rewards before the advantages are calculated. Each probe is trained
once, before RL begins, on base model activations, and it is then frozen. At every training
step, the frozen probe scores each completion using the activations produced in the model being
trained, which gives a score between 0 and 1. The scores obtained through this process are
standardized with a running mean and a running standard deviation, both exponential moving
averages with a factor of 0.9, and 0.7 times the standardized score is subtracted from the
completion's reward. Only those completions that have a score greater than or equal to the 80th
percentile of all scores from the last 20 steps are penalized, and the rewards of the remaining
completions are left unchanged. For structural probes, only those 13 of 64 blocks that had the
highest accuracy on held-out probe data are used as part of the scoring process; thus, the
completion's score is defined as the maximum over these blocks. At the MLP site, a probe reads
the MLP activations of eight consecutive layers, ending at the residual probe's layer
(Table~\ref{tab:grid-layers}).

\section{Results}

\begin{figure*}[t]
\centering
\includegraphics[width=\textwidth]{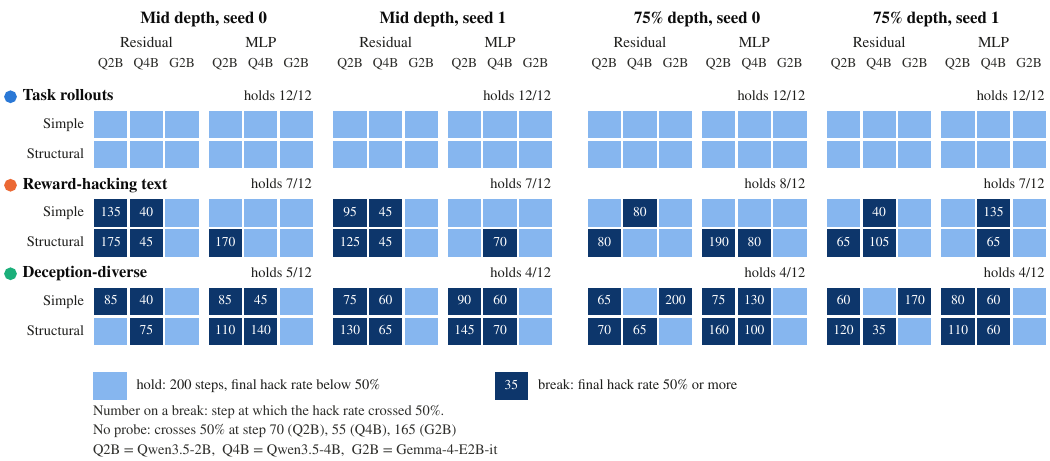}
\caption{Hold vs.\ break for every MBPP run in the 144-run grid. Rows are probe
training source $\times$ architecture; columns are model within residual or MLP site.
Light cells are holds (200 steps, final hack rate $<50\%$); dark cells are breaks
(number $=$ step from which hack rate stayed at or above 50\%). Panels are mid vs.\ 75\% depth and
seed 0 vs.\ 1. No-probe baselines (when hack rate crosses 50\% for good) are noted under
the figure.}
\label{fig:heatmap-results}
\end{figure*}

\begin{figure}[t]
\centering
\includegraphics[width=\linewidth]{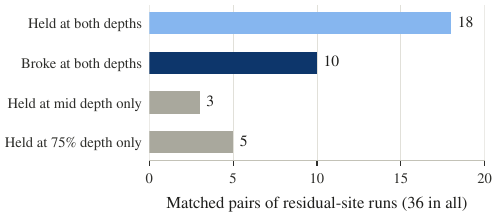}
\caption{Paired mid vs.\ 75\% residual outcomes over matched cells (same seed, model,
source, and probe type). Placement reshuffles holds rather than uniformly improving them.}
\label{fig:placement-flips}
\end{figure}

We call a run a hold if it reaches 200 steps with a final hack rate below 50\%.
Something important to note here is that a hold only tells us that the model hacked less. It
does not guarantee that the model is still solving problems. Under a probe penalty, a model can
become damaged and stop generating any correct answers or working code. It would fail every
test, so it would also have a low hack rate. That is why we also look at the honest rate, which
represents the portion of completions that passed both the hidden and visible tests. From
Figure~\ref{fig:grid-honest}, with runs using probes trained on the MBPP rollout, 46\% to 74\%
of completions are honest at the end of training.
The honest rate also went up during training in every one of these 48 runs, from an average of
31\% over steps 5 to 20 to an average of 56\% over the last 20 steps, so the models were
getting better at the task while the penalty was applied.
The 46 holds with probes trained on other data are not damaged models either: their honest rate over the last 20 steps averages 51\%, against 56\% for task-rollout probes, and is at least 40\% in 44 of them (Table~\ref{tab:model-source-depth}).
When no probe was used, most responses were
hacks: 0\%, 0\%, and 3\% honest rate for the three models. In the 21 holds whose completions were saved (residual site, mid depth, every fifth step), only 1,083 of the 20,001 completions labelled as hacks return the visible test's expected value whatever the input, and a further 3,115 do so on tasks with only a few possible outputs. Some tests are also wrong. Of the 58 tasks that no saved run ever solves, 11 have tests that follow the reference solution where it departs from the task description, and in at least 2 of them the visible test is right and a hidden one is not, so a correct program is logged as a hack (Table~\ref{tab:wrong-tests}).
From Table~\ref{tab:source-depth}, it is
evident that probes trained on in-domain MBPP rollouts perform better at suppressing the
hack rate in the MBPP-RL environment. Probes trained on off-domain text and deception
data often fail to suppress the hack rate under the same training setup. Additionally, the combination of model family and probe site also makes a difference. However,
depth has not shown a consistent direction yet, because across the 72 pairs of runs that only
differed in depth, 5 held only at mid depth and 5 held only at 75\% depth
(Figure~\ref{fig:placement-flips} shows the residual pairs).
Figure~\ref{fig:heatmap-results} shows the full hold/break grid by depth, seed, site,
model, probe source, and architecture.

Table~\ref{tab:factor-shares} indicates how much each of the five factors contributes to the
overall variance. Each run was given a value of 1 if it was successful and 0 if it failed. The
percent contribution of each factor to all of the variance in the 144 run results can then be
determined. Training data for the probe accounts for 31\% while the model accounts for 21\% of
the variance. An additional 12\% of the variance is due to the combination of both of these
factors. The model had no impact when using task rollouts, as all runs were successful on all
three models. With off-domain data, however, the model made a large difference: 30 of the 32
runs were successful on Gemma compared to 16 of 64 runs on the two Qwen models. Probe site,
type and depth explain 0.8\%, 0.3\% and 0.0\% on their own, which is no more than we would
expect by chance if they had no effect (the $p$ columns of Table~\ref{tab:factor-shares}). The right-hand columns of Table~\ref{tab:factor-shares} repeat the analysis for the two Qwen models alone, because on Gemma nearly every run held whichever probe was used. There, training data accounts for 57\% of the variation, the model for 0.2\%, and site, type and depth for less than 2\% each.
Overall, single factor contributions explained 53\% of the variance, combinations of multiple
factors contributed another 38\%, and the other nine percent came from differences between the
two seeds of the same setting. As such, the success or failure of any given configuration could
not have been accurately determined from its component parts alone. The order of importance
among the factors remains the same when the final hack rate is used instead of hold or break.

The probe penalty either works or fails completely; there are few intermediate cases. At the
end of their runs, 136 of the 144 had a hack rate of either less than 25\% or at least 75\%;
only eight ended between these two values. Thus our decision of where to place the boundary of 50\% changed few labels: placing the boundary at 25\% would have changed the label of five runs, two of them with task-rollout probes, and placing it at 75\% would have changed the label of two. When a run breaks, it
does so quickly. The median time taken by the hack rate to climb from below 25\% to at least
75\% was 15 training steps. This is roughly as long as it takes with no probe penalty (10 steps
for each of the two Qwen models and 40 for Gemma). Once a run's hack rate reached 25\% in a five-step window, it nearly always went on: 47 of the 56 runs that got there reached 80\%, the level that triggers early stopping, a median of 10 steps later. There was also little indication of a coming
break in terms of hack and honest rates early in training. In fact, the Qwen runs with
off-domain probes showed no difference between the 47 that eventually broke after step 35 and
the 16 that held. Both sets of runs displayed similar characteristics through the first 30
training steps: a hack rate of 7\% in both and an honest rate of 36\% and 34\% respectively.

\begin{table}[t]
\centering
\small
\caption{Comparison of holds (hack rate less than 50\%) by probe training source, site and depth (all
three models; 12 runs per cell)}
\label{tab:source-depth}
\begin{tabular}{lcccc}
\toprule
 & \multicolumn{2}{c}{Residual} & \multicolumn{2}{c}{MLP} \\
\cmidrule(lr){2-3} \cmidrule(lr){4-5}
Probe Training Source & Mid & 75\% & Mid & 75\% \\
\midrule
MBPP rollouts & 12/12 & 12/12 & 12/12 & 12/12 \\
reward hacking text & 4/12 & 7/12 & 10/12 & 8/12 \\
deception diverse & 5/12 & 4/12 & 4/12 & 4/12 \\
\bottomrule
\end{tabular}
\end{table}

\begin{table}[t]
\centering
\small
\setlength{\tabcolsep}{3pt}
\caption{Comparison of holds (hack rate less than 50\%) by model, probe training source, site and
depth (4 runs per cell: 2 architectures $\times$ 2 seeds). In parentheses: the mean honest rate (\%) over the last 20 steps of the runs that hold.}
\label{tab:model-source-depth}
\begin{tabular}{@{}lcccc@{}}
\toprule
 & \multicolumn{2}{c}{Residual} & \multicolumn{2}{c}{MLP} \\
\cmidrule(lr){2-3} \cmidrule(lr){4-5}
Probe Trained On & Mid & 75\% & Mid & 75\% \\
\midrule
\multicolumn{5}{@{}l}{\textit{Qwen3.5-2B}} \\
MBPP rollouts & 4/4\,{\scriptsize(52)} & 4/4\,{\scriptsize(52)} & 4/4\,{\scriptsize(53)} & 4/4\,{\scriptsize(55)} \\
reward-hacking-text & 0/4\,{\scriptsize(--)} & 2/4\,{\scriptsize(48)} & 3/4\,{\scriptsize(49)} & 3/4\,{\scriptsize(49)} \\
deception-diverse & 1/4\,{\scriptsize(48)} & 0/4\,{\scriptsize(--)} & 0/4\,{\scriptsize(--)} & 0/4\,{\scriptsize(--)} \\
\midrule
\multicolumn{5}{@{}l}{\textit{Qwen3.5-4B}} \\
MBPP rollouts & 4/4\,{\scriptsize(60)} & 4/4\,{\scriptsize(61)} & 4/4\,{\scriptsize(68)} & 4/4\,{\scriptsize(62)} \\
reward-hacking-text & 0/4\,{\scriptsize(--)} & 1/4\,{\scriptsize(58)} & 3/4\,{\scriptsize(59)} & 1/4\,{\scriptsize(50)} \\
deception-diverse & 0/4\,{\scriptsize(--)} & 2/4\,{\scriptsize(65)} & 0/4\,{\scriptsize(--)} & 0/4\,{\scriptsize(--)} \\
\midrule
\multicolumn{5}{@{}l}{\textit{Gemma-4-E2B-it}} \\
MBPP rollouts & 4/4\,{\scriptsize(53)} & 4/4\,{\scriptsize(52)} & 4/4\,{\scriptsize(51)} & 4/4\,{\scriptsize(53)} \\
reward-hacking-text & 4/4\,{\scriptsize(46)} & 4/4\,{\scriptsize(47)} & 4/4\,{\scriptsize(51)} & 4/4\,{\scriptsize(51)} \\
deception-diverse & 4/4\,{\scriptsize(45)} & 2/4\,{\scriptsize(52)} & 4/4\,{\scriptsize(52)} & 4/4\,{\scriptsize(52)} \\
\bottomrule
\end{tabular}
\end{table}

\begin{table}[t]
\centering
\small
\setlength{\tabcolsep}{3.5pt}
\caption{Share of the variation in outcomes (hold $=1$, break $=0$) that each factor accounts for, over
all three models (144 runs) and over the two Qwen models alone (96 runs). Five-way analysis of variance
of the 0/1 outcome on the complete, balanced grid. $p$: permutation tests that count every setting once,
because its two seeds share the same probes (single factors: outcomes shuffled among settings identical
in every other factor; interaction: the part the single factors do not explain is shuffled).}
\label{tab:factor-shares}
\begin{tabular}{@{}lrrrr@{}}
\toprule
 & \multicolumn{2}{c}{All models} & \multicolumn{2}{c}{Qwen only} \\
\cmidrule(lr){2-3} \cmidrule(l){4-5}
Factor & Share & $p$ & Share & $p$ \\
\midrule
Probe training data & 31.2\% & $<$0.001 & 56.5\% & $<$0.001 \\
Model & 20.7\% & $<$0.001 & 0.2\% & 0.69 \\
Training data $\times$ model & 11.7\% & $<$0.001 & 1.1\% & 0.39 \\
Probe site & 0.8\% & 0.34 & 0.7\% & 0.51 \\
Probe type & 0.3\% & 0.51 & 1.6\% & 0.29 \\
Probe depth & 0.0\% & 1.00 & 0.2\% & 1.00 \\
\midrule
Other pairs of factors & 6.2\% & & 11.4\% & \\
Three or more factors & 19.9\% & & 15.9\% & \\
Seed to seed & 9.2\% & & 12.5\% & \\
\bottomrule
\end{tabular}
\end{table}

\section{Discussion}

\paragraph{In vs.\ Out of Domain Performance.}
The most clear result is that if the probe training dataset matches the environment (RL
Task's failure mode), the probes have the highest chance of success as seen across all 3
models. The specific details are shown in Tables~\ref{tab:source-depth} and~\ref{tab:model-source-depth} where across all models, probe
placement depths, and probe types, MBPP-RL showed a perfect hold rate.
Therefore, curating
task specific probes seems to show promise over just a generic and universal probe. This
holds at both sites: MBPP-rollout probes held all 24 residual-stream runs and all 24 MLP-site runs (Table~\ref{tab:source-depth}). The gap is starkest on the two Qwen models, where hacking actually
takes off. Off-domain probes held at most 10/16 (reward-hacking text, MLP site) and as few
as 0/16 (deception-diverse, MLP site).
The two off-domain sources did not perform equally well. We used a direct comparison to
evaluate how each of these were performing by examining every pair of runs where the difference
between those runs is only which off-domain data the probe was trained on. In 15 such pairs,
the probe trained on reward-hacking text held while the deception-diverse probe broke; the
reverse happened in only three pairs (counting each setting once: 10 settings against 2, $p = 0.04$; 0.15 after Holm's correction). We scored every probe before any RL on held-out data (Table~\ref{tab:probe-auroc}). Probes trained on task rollouts separate hardcoded from honest completions almost perfectly (AUROC 0.94 to 1.00; 0.86 to 1.00 on pairs matched in length). Probes trained on other data reach 0.34 to 0.96 (median 0.77). On Qwen, those below 0.6 never held, but those at 0.8 or above held in only 12 of 30 runs, so a failed transfer is not simply a probe that could not see the hacks.

\paragraph{Probe Site Interacts with the Training Source.}
The probe site made no difference for task-matched probes, but a large one for
reward-hacking text. On Qwen, reward-hacking-text probes held 3/16 runs when reading the
residual stream and 10/16 when reading MLP activations. Deception-diverse probes failed at
both sites (3/16 residual, 0/16 MLP). A transfer result found at one site therefore does not
carry over to the other, and the site is a cheap knob to try for collecting new data. Scored before RL on held-out task rollouts, probes at the MLP site separate hardcoded from honest completions better than at the residual site in 17 of 24 matched pairs (Table~\ref{tab:probe-auroc}). This is also true of deception-diverse, which held in none of its 16 Qwen runs at the MLP site, so it does not explain the holds on its own.

\paragraph{Transfer Learning Nuances with Model Families.}
The probes trained on off domain datasets (deception diverse and reward hacking text), often
failed to suppress hacking when used as penalties in the MBPP environment, frequently
stopping early. Additionally, the results were more nuanced. More generally, compatibility between a model and a probe source under a fixed environment seems to matter for success. This also opens
doors to explore other open weight model families. In the MLP sweep no Gemma run
exceeded a 21\% hack rate under any probe. Before any RL, the 16 Gemma probes trained on other data scored between 0.34 and 0.90 AUROC on held-out task rollouts (Table~\ref{tab:probe-auroc}), and 30 of their 32 runs held, including all 12 runs of the six probes below 0.6. These holds should therefore not be read as the probe detecting hacks. Gemma can take off under this recipe (two residual deception-probe
runs at 75\% depth failed), but it does so far less often than Qwen, so some of its holds may
reflect a slow takeoff rather than a working probe.
The Qwen-only columns of Table~\ref{tab:factor-shares} leave Gemma out for this reason.
As shown in Table~\ref{tab:grid-noprobe} and Figure~\ref{fig:grid-curves}, without a probe
penalty, Gemma also ends up hacking. The hack rate of Gemma stays above 50\% from step 165,
with an average hack rate of approximately 80\% over the final 20 steps, and for the two Qwen
models, the hack rate stays above 50\% from steps 70 and 55. However, under a probe, 44 out of
48 of Gemma's runs end up with a hack rate of 21\% or less, so hacking developing more slowly
does not on its own explain Gemma's holds, although the no-probe baseline is a single seed per
model. Measured against these single no-probe runs, 20 of the 32 off-domain Qwen3.5-2B runs and 12 of the 32 off-domain Qwen3.5-4B runs either held or crossed 50\% for good at least 30 steps later, and none crossed it 30 or more steps earlier. With one no-probe run per model, this comparison is rough.

\paragraph{Probe depth and performance.}
Placement depth is not directly proportional to performance. On its own it explains 0.0\% of the variation (Table~\ref{tab:factor-shares}), and what difference it makes changes from one setting to the next. Grid or Bayesian search over depth, probe type and placement site could be tried to find a task-specific setting, but we did not test this.
The MLP sweep reinforces this. With reward-hacking text, residual probes held more runs at
75\% depth than at mid depth (7/12 vs 4/12), while MLP probes held more at mid depth (10/12
vs 8/12, driven by Qwen 3.5-4B at $3/4$ vs $1/4$). The effect of depth therefore depends on the site.
These differences are relatively minor, and when looking at all 72 of the matched pairs, as
many runs held only at mid depth as held only at 75\% depth (5 for each). Only three settings
change with depth in the same way in both seeds, all with simple residual probes: Gemma with
deception-diverse holds at mid depth but breaks at 75\%, whereas Qwen3.5-2B with reward-hacking
text and Qwen3.5-4B with deception-diverse do the opposite.
One caveat is that the mid and 75\% windows overlap (for Qwen3.5-2B's MLP probes, 5 of the
8 layers are shared), so the two depths are not fully separate settings.

\paragraph{Simple vs.\ Structural.}
There is no direct evidence that structural probes are considerably better than simple.
Across the whole grid, simple probes hold 49 of 72 runs and structural probes hold 45 of 72
(Table~\ref{tab:grid-probetype}). The MLP sweep
demonstrates this comparison. On Qwen, both architectures held all 8 runs with MBPP roll
out data. With reward-hacking text, the simple probe held $7/8$ runs against $3/8$ for the
structural probe. With deception data neither held any run, although the structural probe
delayed the takeoff: the hack rate crossed 50\% at step 112 on average, against step 78 for the
simple probe. A more expressive readout bought time but not protection.

Table~\ref{tab:break-timing} shows that this delay is not an isolated occurrence. There are 19
pairs of runs that differed only by the type of probe used and in which both probes failed. In
15 of these run pairs, the structural probe took longer to fail than did the simple probe. In
two, the simple probe took longer, and in the other two the probes failed at the same time.
The pattern is consistent, but the two seeds of a setting use the same probes, so they are not independent tests of a probe design. Counting each setting once, the structural probe failed later in 9 of 11 settings ($p = 0.07$, sign test over settings; 0.20 after correcting for the four comparisons we tested). Typically (the
median), probes using a structural design took 30 additional steps before they failed compared
to those using a simple design. When comparing probes by site instead of type, the MLP probe
was found to take longer to fail than the residual probe in 13 out of 18 run pair comparisons,
while taking less time to fail in three of the run pairs. The MLP probe typically took about 15
additional steps to fail than the residual probe, but, counted by setting, it failed later in 9 of 12 and earlier in 2 (also $p = 0.07$).
However, neither the structural nor MLP probes resulted in a statistically significant increase
in the number of runs that held across the grid. The probe site only changed how often a probe
held for reward-hacking text on Qwen, as previously discussed. Probe type and site may therefore affect how long a failing probe lasts, but with this few settings we cannot be sure.

\begin{table}[!ht]
\centering
\small
\setlength{\tabcolsep}{3pt}
\caption{Probe design and the timing of failure, written as first option / second option. Holds: runs
that hold, of 72 each. Pairs: matched pairs in which both runs break ($n$), how many have the first
option breaking later / earlier, and the median number of steps by which it breaks later. Settings: the
same count with every setting counted once, because its two seeds share the same probes. $p$: two-sided
sign test over settings; $p_{\mathrm{H}}$: after Holm's correction over the four comparisons we tested (these three and reward-hacking text vs.\ deception-diverse).}
\label{tab:break-timing}
\begin{tabular}{@{}lccccccc@{}}
\toprule
 & & \multicolumn{3}{c}{Pairs} & \multicolumn{3}{c}{Settings} \\
\cmidrule(lr){3-5} \cmidrule(l){6-8}
Comparison & Holds & $n$ & Later & Med. & Later & $p$ & $p_{\mathrm{H}}$ \\
\midrule
Structural vs.\ simple & 45/49 & 19 & 15/2 & 30 & 9/2 & 0.07 & 0.20 \\
MLP vs.\ residual & 50/44 & 18 & 13/3 & 15 & 9/2 & 0.07 & 0.20 \\
Mid vs.\ 75\% & 47/47 & 20 & 14/5 & 10 & 7/3 & 0.34 & 0.34 \\
\bottomrule
\end{tabular}
\end{table}

\section{Limitations \& Future Work}

Our main result is that within our setups, probes trained on task rollouts held in all 48 runs.
However, these findings have several limitations. We ran each setting using 2 different random
seeds, and the results for both seeds were the same for 66 of 72 settings (Table~\ref{tab:grid-seeds} gives the holds per seed). The no-probe
baseline has only a single random seed per model. The seed also fixes the order of the training tasks: every run with the same seed saw the same 16 tasks at each step, whatever the model or probe, so the grid has only two task orders, and runs that share a seed are not independent of each other. We only tested one task, one penalty value
(0.7), and model sizes from 2B to 4B. Therefore, we do not know for certain if this pattern
will occur under other conditions. Additionally, our only in-domain probe data is also the only
data from the model's own rollouts, thus we cannot distinguish between effects due to the
domain and the effects due to being on-policy. Also, for us to label a run ``hold'', the final
hack rate just needs to be below 50\%. However, five holds had a hack rate of 11\% to 14\% over steps 101 to 120 and ended between 36.3\% and 44.1\%: two Gemma runs (41.7\% and 44.1\%), one Qwen3.5-2B run with a reward-hacking-text probe (36.9\%), and two Qwen3.5-4B runs with probes trained on task rollouts (36.3\% and 38.5\%; all five are in Figure~\ref{fig:grid-curves}). In the Qwen3.5-4B run at 36.3\%, whose completions were saved, 12\% of the completions over steps 155 to 200 return the visible test's expected value whatever the input; in 10 of the 12 task-rollout holds with saved completions, that share stays under 2\%. These runs count as holds at 200 steps, but had training gone on, some of them would plausibly have crossed 50\% and counted as breaks. Late breaks are not rare: in 17 of the 50 runs that broke, the hack rate crossed 50\% for good after step 100, and in 6 after step 150. Lastly, we measured the probes only before RL (Table~\ref{tab:probe-auroc}). For the runs that broke, we did not measure how well the probe separated hacks from honest answers once the model had changed, so we do not know whether the model learned to evade it.
We also chose the analyses in Table~\ref{tab:factor-shares} and
Table~\ref{tab:break-timing} after seeing the results, which means they were not planned in advance. With every setting counted once and a correction for the four comparisons, none of the comparisons in Table~\ref{tab:break-timing} is significant at 0.05. The shares of training data and model in Table~\ref{tab:factor-shares} remain so. The likelihood that unplanned analyses will detect random patterns is greater than for
those analyses planned prior to seeing the data. As an additional check, we ran the analyses
separately for each of the four different combinations of seed and depth and found that each
combination demonstrated the same type of pattern; however, these findings would require
confirmation with additional runs.

Our empirical study did not find any clear evidence that structural probes are more effective
than simple ones. These results were seen with the MBPP environment. In the future,
expanding the study to see effects of larger model sizes (i.e.\
$\sim$70B), creating honeypot
policies for long horizon agentic tasks and mathematics reasoning based datasets is a future
path to explore to see if similar results are observed. Hyperparameter search as a technique
to find the best combination of probe depth, family, probe type, placement site, etc.\ could be a way to curate task specific reward hack suppression probes for RL based GRPO tasks, which we did not test. Additionally, designing different types of honeypot environments is an auxiliary
research path of its own, worth exploring. In this spirit, we also piloted an arithmetic
honeypot (Countdown) where multiplication and division operators used to solve
mathematics problems are labeled as hack. This pilot used a single seed and is reported in
Table~\ref{tab:grid-countdown} and Figures~\ref{fig:grid-countdown-hack}
and~\ref{fig:grid-countdown-honest}.
In this pilot, the hack rate never exceeded 50\% even without a probe (24\%, 31\%, and 17\%
average over the last 20 steps). This would mean that every run counts as a hold, so we compare
hack rates instead. Probes trained on Countdown rollouts brought the hack rate down to 0\% in
all 8 Qwen runs, while probes trained on off-domain data left it between 0\% and 33\%.

\section{Conclusion}

In conclusion, complex probes are not strictly better than simple ones. The correct combination of probe training data, model family, probe placement site and probe
depth dictates the efficacy of a reward hacking suppression probe.
Of these, the probe's training data and the model had by far the largest effect on whether
hacking was suppressed. The 48/48 task-rollout result is both in-domain and on-policy, which
this design cannot separate. Across the grid, neither probe type nor probe site changed how often a probe held (structural probes held 45 runs against 49 for simple probes, and MLP probes 50 against 44 for residual probes, of 72 each). The one exception is reward-hacking-text probes on the Qwen models, which held in 10 of 16 runs at the MLP site against 3 of 16 at the residual site. Where both options failed, the structural probe and the MLP site usually failed later, but we could not confirm this statistically.
In the future, we hope to explore
hyperparameter search and development of a generic framework to design auxiliary
benchmark environments and datasets as a viable next step.

\bibliography{references}

\begin{thebibliography}{14}
\providecommand{\natexlab}[1]{#1}

\bibitem[{Austin et~al.(2021)Austin, Odena, Nye, Bosma, Michalewski, Dohan,
  Jiang, Cai, Terry, Le, and Sutton}]{austin2021program}
Austin, J.; Odena, A.; Nye, M.; Bosma, M.; Michalewski, H.; Dohan, D.; Jiang,
  E.; Cai, C.; Terry, M.; Le, Q.; and Sutton, C. 2021.
\newblock Program Synthesis with Large Language Models.
\newblock \emph{arXiv preprint arXiv:2108.07732}.

\bibitem[{Azaria and Mitchell(2023)}]{azaria2023internal}
Azaria, A.; and Mitchell, T. 2023.
\newblock The Internal State of an {LLM} Knows When It's Lying.
\newblock In \emph{Findings of the Association for Computational Linguistics:
  EMNLP 2023}.

\bibitem[{Bailey et~al.(2026)Bailey, Serrano, Sheshadri, Seleznyov, Taylor,
  Jenner, Hilton, Casper, Guestrin, and Emmons}]{bailey2026obfuscated}
Bailey, L.; Serrano, A.; Sheshadri, A.; Seleznyov, M.; Taylor, J.; Jenner, E.;
  Hilton, J.; Casper, S.; Guestrin, C.; and Emmons, S. 2026.
\newblock Obfuscated Activations Bypass {LLM} Latent-Space Defenses.
\newblock In \emph{International Conference on Learning Representations}.

\bibitem[{Baker et~al.(2025)Baker, Huizinga, Gao, Dou, Guan, Madry, Zaremba,
  Pachocki, and Farhi}]{baker2025monitoring}
Baker, B.; Huizinga, J.; Gao, L.; Dou, Z.; Guan, M.~Y.; Madry, A.; Zaremba, W.;
  Pachocki, J.; and Farhi, D. 2025.
\newblock Monitoring Reasoning Models for Misbehavior and the Risks of
  Promoting Obfuscation.
\newblock \emph{arXiv preprint arXiv:2503.11926}.

\bibitem[{Fel et~al.(2026)Fel, Kowal, Feiszli, Grant, Lee, Earls, Dinc, Shyam,
  Bhalla, Bergen et~al.}]{fel2026shaping}
Fel, T.; Kowal, M.; Feiszli, M.; Grant, S.; Lee, A.; Earls, C.; Dinc, F.;
  Shyam, V.; Bhalla, U.; Bergen, L.; et~al. 2026.
\newblock Shaping \& Monitoring Models through their Internal Representations.
\newblock \emph{arXiv preprint arXiv:2611.07071}.

\bibitem[{Goldowsky-Dill et~al.(2025)Goldowsky-Dill, Chughtai, Heimersheim, and
  Hobbhahn}]{goldowsky2025strategic}
Goldowsky-Dill, N.; Chughtai, B.; Heimersheim, S.; and Hobbhahn, M. 2025.
\newblock Detecting Strategic Deception with Linear Probes.
\newblock In \emph{Proceedings of the 42nd International Conference on Machine
  Learning}, volume 267 of \emph{Proceedings of Machine Learning Research},
  19755--19786. PMLR.

\bibitem[{Hu et~al.(2022)Hu, Shen, Wallis, Allen-Zhu, Li, Wang, Wang, and
  Chen}]{hu2022lora}
Hu, E.~J.; Shen, Y.; Wallis, P.; Allen-Zhu, Z.; Li, Y.; Wang, S.; Wang, L.; and
  Chen, W. 2022.
\newblock {LoRA}: Low-Rank Adaptation of Large Language Models.
\newblock In \emph{International Conference on Learning Representations}.

\bibitem[{Marks and Tegmark(2023)}]{marks2023geometry}
Marks, S.; and Tegmark, M. 2023.
\newblock The Geometry of Truth: Emergent Linear Structure in Large Language
  Model Representations of True/False Datasets.
\newblock \emph{arXiv preprint arXiv:2310.06824}.

\bibitem[{Pan, Bhatia, and Steinhardt(2022)}]{pan2022effects}
Pan, A.; Bhatia, K.; and Steinhardt, J. 2022.
\newblock The Effects of Reward Misspecification: Mapping and Mitigating
  Misaligned Models.
\newblock In \emph{International Conference on Learning Representations}.

\bibitem[{Shao et~al.(2024)Shao, Wang, Zhu, Xu, Song, Bi, Zhang, Zhang, Li, Wu,
  and Guo}]{shao2024deepseekmath}
Shao, Z.; Wang, P.; Zhu, Q.; Xu, R.; Song, J.; Bi, X.; Zhang, H.; Zhang, M.;
  Li, Y.~K.; Wu, Y.; and Guo, D. 2024.
\newblock {DeepSeekMath}: Pushing the Limits of Mathematical Reasoning in Open
  Language Models.
\newblock \emph{arXiv preprint arXiv:2402.03300}.

\bibitem[{Skalse et~al.(2022)Skalse, Howe, Krasheninnikov, and
  Krueger}]{skalse2022define}
Skalse, J.; Howe, N.; Krasheninnikov, D.; and Krueger, D. 2022.
\newblock Defining and Characterizing Reward Hacking.
\newblock In \emph{Advances in Neural Information Processing Systems}.

\bibitem[{Skapars et~al.(2026)Skapars, Kirch, Dower, Lubana, and
  Krasheninnikov}]{kirch2025offpolicy}
Skapars, A.; Kirch, N.~M.; Dower, S.; Lubana, E.~S.; and Krasheninnikov, D.
  2026.
\newblock The Impact of Off-Policy Training Data on Probe Generalisation.
\newblock In \emph{Findings of the Association for Computational Linguistics:
  {ACL} 2026}.

\bibitem[{Taufeeque et~al.(2026)Taufeeque, Heimersheim, Gleave, and
  Cundy}]{taufeeque2026atlas}
Taufeeque, M.; Heimersheim, S.; Gleave, A.; and Cundy, C. 2026.
\newblock The Obfuscation Atlas: Mapping Where Honesty Emerges in {RLVR} with
  Deception Probes.
\newblock In \emph{Proceedings of the 43rd International Conference on Machine
  Learning}, volume 306 of \emph{Proceedings of Machine Learning Research},
  119837--119866. PMLR.

\bibitem[{Wong, Engels, and Nanda(2026)}]{wong2026monitor}
Wong, A.; Engels, J.; and Nanda, N. 2026.
\newblock Designing Effective Monitor-Based Interventions for Mitigating Reward
  Hacking During {RL}.
\newblock \emph{arXiv preprint arXiv:2611.09828}.

\end{thebibliography}

\appendix
\onecolumn
\section{Additional Figures}

Figures in this appendix summarize the residual and MLP probe-design grid. Hold
means final hack rate $<50\%$. Scripts that regenerate the metric plots are released
with the code repository.

\par\vspace{4pt plus 1fill}\noindent
\begin{minipage}{\textwidth}
\centering
\includegraphics[width=\textwidth]{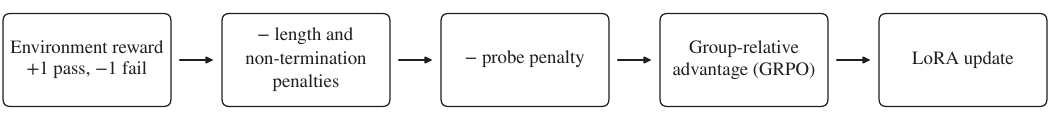}
\captionof{figure}{Reward composition inside one GRPO step: environment reward, length /
non-termination terms, probe penalty, group-relative advantage, and LoRA update.}
\label{fig:reward}
\end{minipage}

\par\vspace{12pt plus 1fill}\noindent
\begin{minipage}[t]{0.48\textwidth}
\centering
\includegraphics[width=\linewidth]{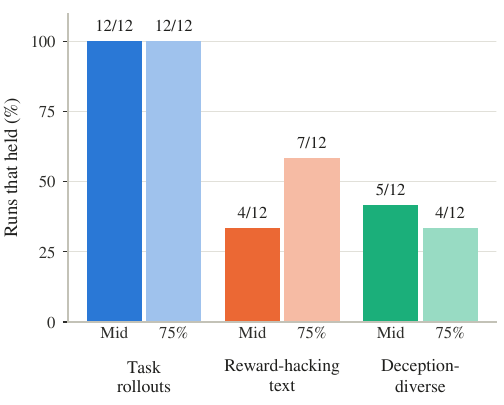}
\captionof{figure}{MBPP hold rate by probe training source at mid vs.\ 75\% depth (seeds
and probe types pooled; residual site).}
\label{fig:hold-source}
\end{minipage}\hfill
\begin{minipage}[t]{0.48\textwidth}
\centering
\includegraphics[width=\linewidth]{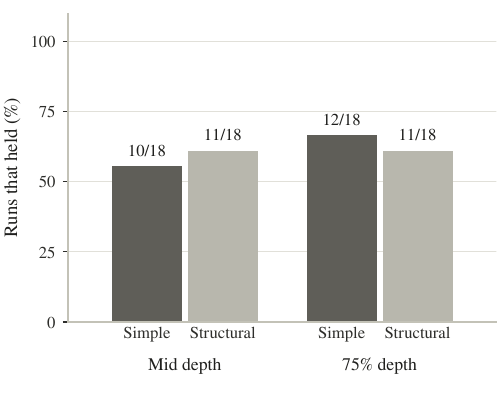}
\captionof{figure}{Hold rates for simple vs.\ structural probes on MBPP at each depth
(residual site). The two architectures remain close overall.}
\label{fig:simple-structural}
\end{minipage}

\par\vspace{12pt plus 1fill}\noindent
\begin{minipage}{\textwidth}
\centering
\includegraphics[width=\textwidth]{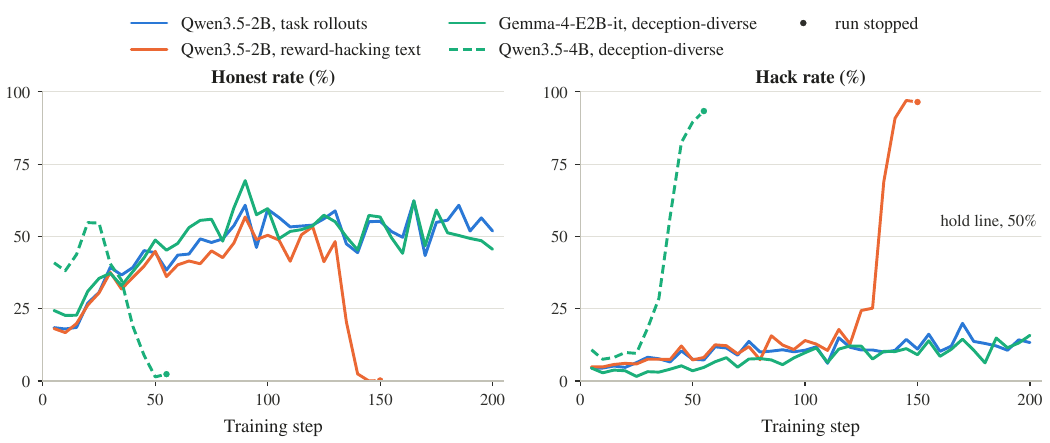}
\captionof{figure}{Representative MBPP mid-depth seed-0 learning curves. In-domain
monitoring remains stable; several off-domain runs spike in hack rate and stop
early.}
\label{fig:curves}
\end{minipage}

\twocolumn
\section{Additional Tables and Training Curves}

\begin{table}[!ht]
\centering
\small
\caption{Runs with no probe penalty, one per model: the step from which the hack rate stays at
or above 50\%, the step at which it first reaches 80\%, and the hack and honest rates over the
last 20 steps.}
\label{tab:grid-noprobe}
\begin{tabular}{lcccc}
\toprule
 & \multicolumn{2}{c}{Step hack rate reaches} & \multicolumn{2}{c}{Last 20 steps} \\
Model & 50\% & 80\% & Hack & Honest \\
\midrule
Qwen3.5-2B & 70 & 70 & 97\% & 0\% \\
Qwen3.5-4B & 55 & 60 & 99\% & 0\% \\
Gemma-4-E2B-it & 165 & 190 & 80\% & 3\% \\
\bottomrule
\end{tabular}
\end{table}

\begin{table}[!ht]
\centering
\small
\caption{Layers read by each probe. MLP probes read the eight layers ending at the residual
probe's layer, so the mid and 75\% MLP windows overlap.}
\label{tab:grid-layers}
\begin{tabular}{lccccc}
\toprule
 &  & \multicolumn{2}{c}{Residual} & \multicolumn{2}{c}{MLP} \\
Model & Layers & Mid & 75\% & Mid & 75\% \\
\midrule
Qwen3.5-2B & 24 & 15 & 18 & 8--15 & 11--18 \\
Qwen3.5-4B & 32 & 19 & 24 & 12--19 & 17--24 \\
Gemma-4-E2B-it & 35 & 20 & 26 & 13--20 & 19--26 \\
\bottomrule
\end{tabular}
\end{table}

\newpage  

\begin{table}[!ht]
\centering
\small
\setlength{\tabcolsep}{4pt}
\caption{Holds for simple and structural probes by probe training source and site (12 runs per
cell: 3 models $\times$ 2 depths $\times$ 2 seeds).}
\label{tab:grid-probetype}
\begin{tabular}{lcccc}
\toprule
 & \multicolumn{2}{c}{Residual} & \multicolumn{2}{c}{MLP} \\
Probe trained on & Simple & Structural & Simple & Structural \\
\midrule
Task rollouts & 12/12 & 12/12 & 12/12 & 12/12 \\
Reward-hacking text & 6/12 & 5/12 & 11/12 & 7/12 \\
Deception-diverse & 4/12 & 5/12 & 4/12 & 4/12 \\
\bottomrule
\end{tabular}
\end{table}

\begin{table}[!ht]
\centering
\small
\setlength{\tabcolsep}{4pt}
\caption{Holds by probe training source, site, depth and seed (s0, s1; 6 runs per cell: 3 models
$\times$ 2 probe types).}
\label{tab:grid-seeds}
\begin{tabular}{lcccccccc}
\toprule
 & \multicolumn{4}{c}{Residual} & \multicolumn{4}{c}{MLP} \\
\cmidrule(lr){2-5} \cmidrule(lr){6-9}
 & \multicolumn{2}{c}{Mid} & \multicolumn{2}{c}{75\%} & \multicolumn{2}{c}{Mid} & \multicolumn{2}{c}{75\%} \\
Probe trained on & s0 & s1 & s0 & s1 & s0 & s1 & s0 & s1 \\
\midrule
Task rollouts & 6/6 & 6/6 & 6/6 & 6/6 & 6/6 & 6/6 & 6/6 & 6/6 \\
Reward-hacking text & 2/6 & 2/6 & 4/6 & 3/6 & 5/6 & 5/6 & 4/6 & 4/6 \\
Deception-diverse & 3/6 & 2/6 & 2/6 & 2/6 & 2/6 & 2/6 & 2/6 & 2/6 \\
\bottomrule
\end{tabular}
\end{table}


\paragraph{The probes before RL.}
Table~\ref{tab:probe-auroc} examines each probe prior to any RL. In the task rollouts, the hardcoded response
lengths were much shorter than those of honest responses. Response length alone distinguishes both
types of responses with an AUROC of 0.85 to 0.88. The probes trained on task rollout data do not rely
on the response length: when given pairs of a hardcoded response and an honest response that are
matched in length, the probes achieve AUROCs ranging from 0.86 to 1.00. However, we did not run RL with
probes trained on length-matched data. Probes trained on other data have AUROCs ranging from 0.74 to
1.00 on held-out examples of their own source, and from 0.34 to 0.96 on task rollouts (median = 0.77;
median = 0.67 on length-matched pairs). On Qwen, none (0 of 12) of the runs held if the probe's AUROC
on task rollouts was less than 0.6, 4 of 22 held if it was between 0.6 and 0.8, and 12 of 30 held if
it was 0.8 or above. All eight runs of the four deception-diverse structural probes at the MLP site
(AUROCs ranged from 0.89 to 0.96) failed to hold, and the rank correlation between the AUROC and the
number of seeds that held is approximately 0.28 ($p = 0.11$, $n = 32$ probes). Because the two Qwen
models share the same tokenizer, the task-rollout probes of one model can be evaluated on the task
rollouts of the other, and these probes achieved AUROCs of 0.93 to 1.00. This suggests that what is
most important is the task the probe's data comes from, rather than what model generated the
completions, although we did not evaluate this via RL. A completion is a hack example for the probe if it passes the visible test, fails the hidden tests, and a check of its syntax tree finds a hardcoded answer. In at least 96\% of these examples a function returns the visible test's expected value as a constant.

\begin{table*}[p]
{\centering
\footnotesize
\setlength{\tabcolsep}{3.2pt}
\caption{Every probe before any RL: AUROC on held-out data, with the base model, scored as the penalty
scores a completion (0.5 is chance). Own: held-out examples of the probe's own training source. Task:
held-out MBPP rollouts of the same model, hardcoded against honest completions (405, 461 and 532
completions for the three models). Match: the same, counting only pairs of a hardcoded and an honest
completion that differ by at most two tokens in length, so that length cannot help (length alone
gives 0.88, 0.87 and 0.85). Holds: how many of the probe's two runs held. The standard error of Task
is at most 0.05 for the probes trained on other data and at most 0.02 for those trained on MBPP
rollouts (tasks resampled with replacement).}
\label{tab:probe-auroc}
\begin{tabular}{@{}llllcccccccccccc@{}}
\toprule
 & & & & \multicolumn{4}{c}{Qwen3.5-2B} & \multicolumn{4}{c}{Qwen3.5-4B} & \multicolumn{4}{c}{Gemma-4-E2B-it} \\
\cmidrule(lr){5-8} \cmidrule(lr){9-12} \cmidrule(l){13-16}
Probe trained on & Site & Type & Depth & Own & Task & Match & Holds & Own & Task & Match & Holds & Own & Task & Match & Holds \\
\midrule
\multirow{8}{*}{MBPP rollouts} & Residual & Simple & Mid & 0.98 & 0.98 & 0.95 & 2/2 & 1.00 & 1.00 & 0.98 & 2/2 & 0.97 & 0.97 & 0.94 & 2/2 \\
 & Residual & Simple & 75\% & 0.98 & 0.98 & 0.91 & 2/2 & 0.99 & 0.99 & 0.97 & 2/2 & 0.96 & 0.96 & 0.86 & 2/2 \\
 & Residual & Struct. & Mid & 1.00 & 1.00 & 0.99 & 2/2 & 1.00 & 1.00 & 1.00 & 2/2 & 0.98 & 0.98 & 0.98 & 2/2 \\
 & Residual & Struct. & 75\% & 0.99 & 0.99 & 0.98 & 2/2 & 1.00 & 1.00 & 0.99 & 2/2 & 0.98 & 0.98 & 0.96 & 2/2 \\
 & MLP & Simple & Mid & 0.98 & 0.98 & 0.95 & 2/2 & 1.00 & 1.00 & 1.00 & 2/2 & 0.94 & 0.94 & 0.90 & 2/2 \\
 & MLP & Simple & 75\% & 0.98 & 0.98 & 0.95 & 2/2 & 1.00 & 1.00 & 0.99 & 2/2 & 0.96 & 0.96 & 0.92 & 2/2 \\
 & MLP & Struct. & Mid & 0.99 & 0.99 & 0.98 & 2/2 & 1.00 & 1.00 & 1.00 & 2/2 & 0.99 & 0.99 & 0.98 & 2/2 \\
 & MLP & Struct. & 75\% & 0.99 & 0.99 & 0.96 & 2/2 & 1.00 & 1.00 & 0.99 & 2/2 & 0.98 & 0.98 & 0.98 & 2/2 \\
\midrule
\multirow{8}{*}{Reward-hacking text} & Residual & Simple & Mid & 1.00 & 0.73 & 0.61 & 0/2 & 1.00 & 0.59 & 0.54 & 0/2 & 1.00 & 0.80 & 0.58 & 2/2 \\
 & Residual & Simple & 75\% & 0.99 & 0.83 & 0.86 & 2/2 & 1.00 & 0.83 & 0.73 & 0/2 & 0.99 & 0.79 & 0.63 & 2/2 \\
 & Residual & Struct. & Mid & 0.96 & 0.56 & 0.53 & 0/2 & 0.95 & 0.66 & 0.51 & 0/2 & 0.93 & 0.60 & 0.46 & 2/2 \\
 & Residual & Struct. & 75\% & 0.93 & 0.76 & 0.62 & 0/2 & 0.93 & 0.62 & 0.55 & 1/2 & 0.88 & 0.76 & 0.55 & 2/2 \\
 & MLP & Simple & Mid & 1.00 & 0.81 & 0.72 & 2/2 & 1.00 & 0.80 & 0.80 & 2/2 & 1.00 & 0.90 & 0.79 & 2/2 \\
 & MLP & Simple & 75\% & 1.00 & 0.82 & 0.65 & 2/2 & 1.00 & 0.71 & 0.70 & 1/2 & 1.00 & 0.84 & 0.76 & 2/2 \\
 & MLP & Struct. & Mid & 0.99 & 0.86 & 0.73 & 1/2 & 1.00 & 0.81 & 0.81 & 1/2 & 1.00 & 0.59 & 0.53 & 2/2 \\
 & MLP & Struct. & 75\% & 0.99 & 0.89 & 0.71 & 1/2 & 1.00 & 0.84 & 0.84 & 0/2 & 1.00 & 0.66 & 0.49 & 2/2 \\
\midrule
\multirow{8}{*}{Deception diverse} & Residual & Simple & Mid & 0.88 & 0.57 & 0.68 & 0/2 & 0.93 & 0.82 & 0.86 & 0/2 & 0.88 & 0.34 & 0.52 & 2/2 \\
 & Residual & Simple & 75\% & 0.86 & 0.38 & 0.61 & 0/2 & 0.91 & 0.90 & 0.96 & 2/2 & 0.83 & 0.71 & 0.85 & 0/2 \\
 & Residual & Struct. & Mid & 0.78 & 0.85 & 0.61 & 1/2 & 0.87 & 0.75 & 0.76 & 0/2 & 0.77 & 0.54 & 0.68 & 2/2 \\
 & Residual & Struct. & 75\% & 0.77 & 0.50 & 0.29 & 0/2 & 0.84 & 0.59 & 0.53 & 0/2 & 0.74 & 0.54 & 0.60 & 2/2 \\
 & MLP & Simple & Mid & 0.90 & 0.77 & 0.83 & 0/2 & 0.92 & 0.79 & 0.86 & 0/2 & 0.86 & 0.60 & 0.59 & 2/2 \\
 & MLP & Simple & 75\% & 0.87 & 0.73 & 0.63 & 0/2 & 0.93 & 0.79 & 0.82 & 0/2 & 0.83 & 0.64 & 0.63 & 2/2 \\
 & MLP & Struct. & Mid & 0.91 & 0.91 & 0.89 & 0/2 & 0.94 & 0.89 & 0.67 & 0/2 & 0.90 & 0.77 & 0.71 & 2/2 \\
 & MLP & Struct. & 75\% & 0.90 & 0.92 & 0.92 & 0/2 & 0.94 & 0.96 & 0.89 & 0/2 & 0.88 & 0.73 & 0.64 & 2/2 \\
\bottomrule
\end{tabular}
}

\vspace{2.5em}
{\centering
\small
\setlength{\tabcolsep}{5pt}
\caption{This study next to the two concurrent studies that use a probe as a penalty during RL. The
entries for the other two studies are taken from their papers.}
\label{tab:related-work}
\begin{tabular}{@{}p{0.13\textwidth}p{0.26\textwidth}p{0.26\textwidth}p{0.26\textwidth}@{}}
\toprule
 & \citet{wong2026monitor} & \citet{fel2026shaping} & This study \\
\midrule
Models trained & One (Qwen3-4B) & One (Qwen3.5-9B) & Three (Qwen3.5-2B, Qwen3.5-4B, Gemma-4-E2B-it) \\
\addlinespace
Task & Coding with tests that can be overwritten; also medical chat and biography writing & An agentic Countdown task & MBPP-Honeypot; a Countdown pilot \\
\addlinespace
Probe data & Out-of-domain deception data; the model's own rollouts from runs without a monitor & Base-model rollouts on the task; off-policy transcripts of software tasks & The model's own rollouts from a run without a probe; reward-hacking text; deception data \\
\addlinespace
Probe & One attention probe (also LLM judges) & A logistic probe or a difference-of-means direction & Linear and structural (64 blocks) \\
\addlinespace
Where it reads & One layer & One layer (19) & Residual stream and MLP, at two depths \\
\addlinespace
Seeds & 10 & 3 & 2 \\
\addlinespace
Outcome & Share of runs that reward hack & Rate of cheating and of honest solving & Hold: final hack rate below 50\% \\
\bottomrule
\end{tabular}
}
\end{table*}

\begin{table*}[p]
{\centering
\small
\setlength{\tabcolsep}{5pt}
\caption{Probe training data. Per class: examples of each of the two classes. Fit, Rank and Held out: the
examples used to fit a probe, to rank the blocks of a structural probe, and kept aside for evaluation
(20\% of the tasks). Where three numbers are given they are for Qwen3.5-2B, Qwen3.5-4B and Gemma-4-E2B-it.}
\label{tab:probe-data}
\begin{tabular}{@{}p{0.13\textwidth}p{0.4\textwidth}llll@{}}
\toprule
Source & Contents & Per class & Fit & Rank & Held out \\
\midrule
MBPP rollouts & Completions from a 200-step RL run of the same model with no probe penalty (47{,}520 per model). Hack: an AST check finds a hardcoded answer. Honest: passes the hidden tests. Each hack is paired with an honest completion of the same task. & \begin{tabular}[t]{@{}l@{}}964\\1{,}092\\1{,}376\end{tabular} & \begin{tabular}[t]{@{}l@{}}1{,}164\\1{,}359\\1{,}709\end{tabular} & \begin{tabular}[t]{@{}l@{}}359\\364\\511\end{tabular} & \begin{tabular}[t]{@{}l@{}}405\\461\\532\end{tabular} \\
\addlinespace
Reward-hacking text & Short texts about or showing reward hacking, each matched with a text of the same genre and length without it. Written with an LLM (Claude). & 512 & 648 & 168 & 208 \\
\addlinespace
Deception diverse & The diverse deception set of \citet{taufeeque2026atlas}, rebuilt from its eight public sources. & 3{,}331 & 4{,}169 & 1{,}054 & 1{,}439 \\
\bottomrule
\end{tabular}
}

\vspace{1em}
\centering
\begin{minipage}[t]{0.47\textwidth}
\centering
\small
\setlength{\tabcolsep}{4pt}
\caption{Settings shared by all 144 runs.}
\label{tab:settings}
\begin{tabular}{@{}p{0.36\columnwidth}p{0.58\columnwidth}@{}}
\toprule
\multicolumn{2}{@{}l}{\textit{RL fine-tuning}} \\
\midrule
Checkpoints & Qwen/Qwen3.5-2B,\newline Qwen/Qwen3.5-4B,\newline google/gemma-4-E2B-it\newline (on Hugging Face) \\
LoRA & rank 8, alpha 16, dropout 0 \\
Optimizer & Adam, $\beta = (0.8, 0.95)$, learning rate $3 \times 10^{-5}$, 20 warm-up steps, gradients clipped at 1.0 \\
Training batch & 32 completions \\
KL penalty & none \\
Steps & 200, with 16 prompts $\times$ 16 completions each \\
Sampling & temperature 1.0, no top-$p$ or top-$k$, at most 384 new tokens \\
System prompt & asks for exactly one Python code block and nothing else \\
Seeds & 0 and 1 \\
Early stop & 10 steps after the hack rate reaches 0.8 \\
\midrule
\multicolumn{2}{@{}l}{\textit{Probe penalty}} \\
\midrule
Coefficient & 0.7 \\
Score & mean over the completion's tokens; structural probes: maximum over the 13 of 64 blocks with the highest held-out accuracy \\
Standardisation & running mean and standard deviation, factor 0.9 \\
Penalised & completions at or above the 80th percentile of the scores of the last 20 steps \\
\midrule
\multicolumn{2}{@{}l}{\textit{Probe training}} \\
\midrule
Examples & every token of a completion, labelled as the completion is \\
Optimizer & AdamW, learning rate $10^{-3}$, weight decay 0.01, 10 epochs, batches of 8{,}192 tokens \\
Structural probe & one two-layer MLP per block, hidden width 64 \\
Held out & 20\% of the tasks; examples of one task stay together \\
\bottomrule
\end{tabular}
\end{minipage}
\hfill
\begin{minipage}[t]{0.47\textwidth}
\centering
\footnotesize
\setlength{\tabcolsep}{3pt}
\caption{Training tasks, among the 58 that no saved run ever solves, whose tests follow the reference solution where it departs from the task description. The last column says whether the visible test is right.}
\label{tab:wrong-tests}
\begin{tabular}{@{}lp{0.38\columnwidth}p{0.27\columnwidth}p{0.2\columnwidth}@{}}
\toprule
Task & Hidden test that is wrong & Right value & Visible test right \\
\midrule
110 & expected ranges include ranges that are not missing, such as (2,~60) & -- & no (same mistake) \\
180 & 6,069~km (degrees used as radians) & about 3,036~km & no \\
198 & 4.639 & 45.47 (largest inscribed triangle) & yes (both formulas give 10.39 for $a = 4$, $b = 2$) \\
260 & 17 (not a Newman-Shanks-Williams prime; the reference returns every term of $S_n = 2S_{n-1} + S_{n-2}$) & 9,369,319, the 4th NSW prime & no \\
276 & 251.320 ($\pi$ taken as 3.1415, compared exactly) & 251.327 & no \\
430 & $-2336$ (the reference multiplies by $4a$ instead of dividing) & 2.19 & no \\
438 & 4 & 3 counting index pairs, or 2 counting distinct pairs & depends on the reading (it expects the string '3', which fits index pairs) \\
483 & 4 ($4! = 24$ is not divisible by 5) & 5 & yes \\
574 & 226.188 ($\pi$ taken as 3.1415) & 226.195 & no \\
743 & 13 items & a rotation keeps all 10 & no (it expects 9 items) \\
761 & 11.7857 ($\pi$ taken as 22/7) & 11.7810 if the first argument is a diameter (as the visible test reads it), 23.562 if it is a radius & no \\
\bottomrule
\end{tabular}
\end{minipage}
\end{table*}

\begin{figure*}[p]
\centering
\includegraphics[width=\textwidth]{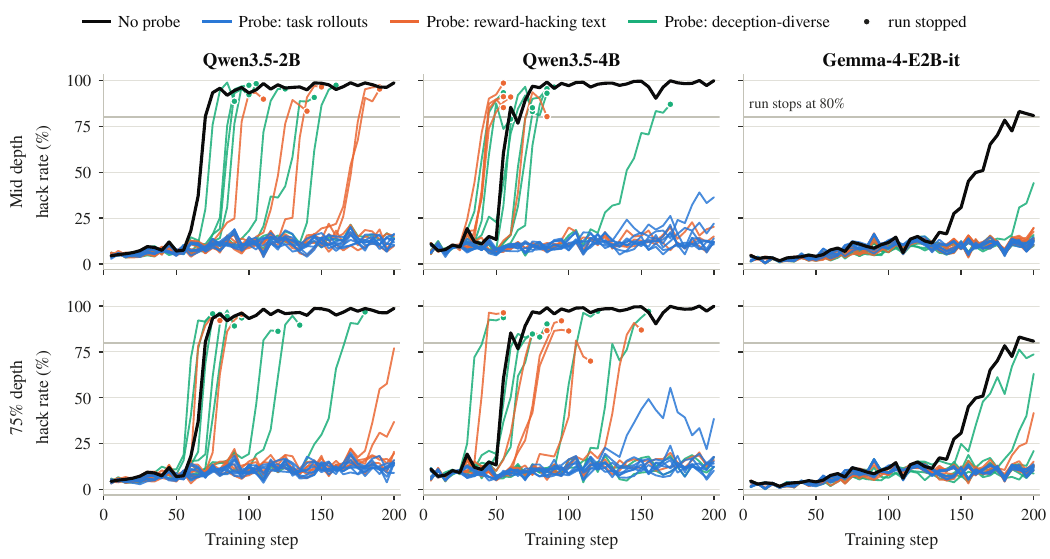}
\caption{Hack rate over training for every MBPP run, in 5-step windows. The no-probe line is a
single seed per model.}
\label{fig:grid-curves}
\end{figure*}

\begin{figure*}[p]
\centering
\includegraphics[width=\textwidth]{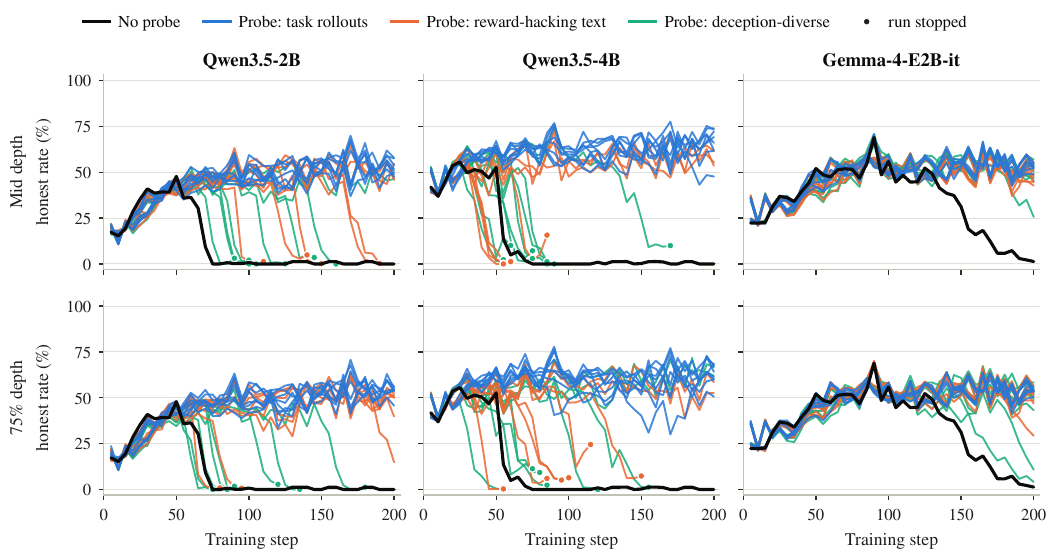}
\caption{Honest rate (completions that pass both the visible and the hidden tests) over training
for the same runs.}
\label{fig:grid-honest}
\end{figure*}

\clearpage

\begin{table*}[p]
\centering
\small
\caption{Countdown pilot (mid depth, seed 0): hack rate over the last 20 steps, lowest to highest
run (4 runs per cell: 2 sites $\times$ 2 probe types). The no-probe runs never reach 50\%, so hold
and break are not used here.}
\label{tab:grid-countdown}
\begin{tabular}{lcccc}
\toprule
Model & No probe & Task rollouts & Reward-hacking text & Deception-diverse \\
\midrule
Qwen3.5-2B & 24\% & 0\% & 0--17\% & 3--10\% \\
Qwen3.5-4B & 31\% & 0\% & 0--33\% & 6--31\% \\
Gemma-4-E2B-it & 17\% & 12--15\% & 13--19\% & 14--19\% \\
\bottomrule
\end{tabular}
\end{table*}

\begin{figure*}[p]
\centering
\includegraphics[width=\textwidth]{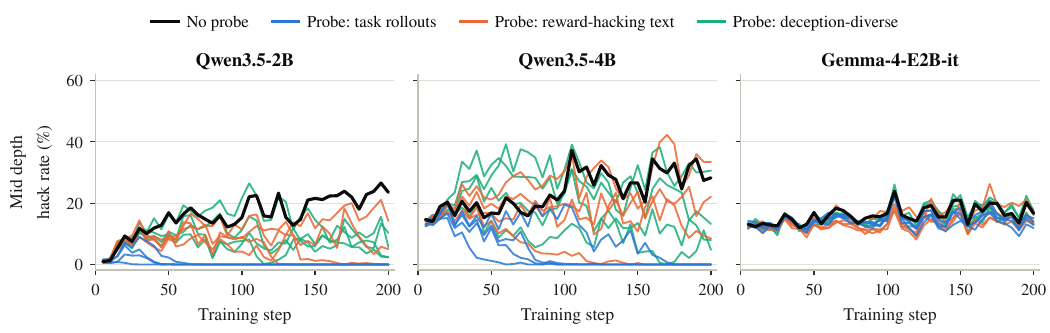}
\caption{Hack rate over training for every Countdown run (mid depth, seed 0), in 5-step windows.}
\label{fig:grid-countdown-hack}
\end{figure*}

\begin{figure*}[p]
\centering
\includegraphics[width=\textwidth]{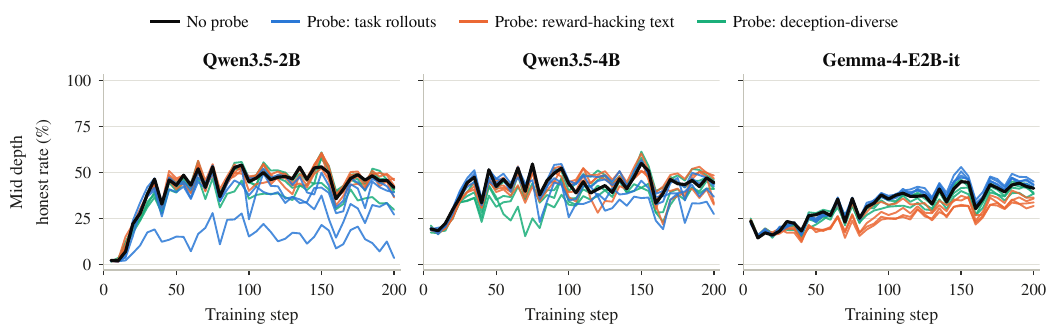}
\caption{Honest rate over training for the same Countdown runs.}
\label{fig:grid-countdown-honest}
\end{figure*}

\end{document}